\documentclass[journal]{IEEEtran}
\usepackage{cite}
\usepackage{amsmath,amssymb,amsfonts}
\usepackage{algorithmic}
\usepackage{algorithm}
\usepackage{array}
\usepackage{graphicx}
\usepackage{textcomp}
\usepackage{url}
\usepackage{booktabs}
\usepackage{multirow}
\def\BibTeX{{\rm B\kern-.05em{\sc i\kern-.025em b}\kern-.08em
    T\kern-.1667em\lower.7ex\hbox{E}\kern-.125emX}}
\begin{document}

\title{Reliability-Aware Contactless Electrocardiogram Monitoring via End-to-End Learning From Raw FMCW Radar Signals}

\author{Jiawei Jia, Sheng-quan Xie, \IEEEmembership{Fellow, IEEE}, and Zhi-qiang Zhang, \IEEEmembership{Senior Member, IEEE}
\thanks{This work has been submitted to the IEEE for possible publication. Copyright may be transferred without notice, after which this version may no longer be accessible.}
\thanks{\textit{(Corresponding author: Zhi-qiang Zhang.)}}
\thanks{This work involved human subjects in its research. Approval of all ethical and experimental procedures and protocols was granted by the Engineering and Physical Sciences Faculty Research Ethics Committee of the University of Leeds under Application No. EPS FREC 1545.}
\thanks{The authors are with the School of Electronic and Electrical Engineering, University of Leeds, Leeds LS2 9JT, U.K. (e-mail: eljj@leeds.ac.uk; S.Q.Xie@leeds.ac.uk; Z.Zhang3@leeds.ac.uk).}}

\maketitle

\begin{abstract}
Long-term electrocardiogram (ECG) monitoring with skin electrodes causes discomfort, whereas frequency-modulated continuous-wave (FMCW) radar can reconstruct the ECG without skin contact. However, body motion easily corrupts the weak cardiac component of the radar signal, and an erroneous reconstruction can look as plausible as a correct one. In this article, we propose a reliability-aware contactless ECG monitoring method, which outputs a continuous ECG together with a calibrated reliability for each second. An end-to-end dual-branch network reconstructs the ECG waveform and detects heartbeats directly from raw radar signals, with a front end that tracks the chest frame by frame and samples multiple points on the chest, and a beat branch that reads the features of the waveform branch to decouple heartbeat detection from waveform reconstruction. Following the beat-by-beat comparison used for medical devices, the detection confidence, missed-beat evidence, and interval deviation in the network's outputs are combined into the probability that each second is reliable. Experiments on seven healthy subjects sitting still or leaning forward give median correlations with the reference ECG of 0.940 and 0.858, respectively. Without body motion, the per-second accuracy is 99.8\%, and all erroneous seconds lie among the 5\% of these seconds with the lowest reliability. With body motion, the seconds with a reliability of at least 0.9, about 40\% of them, reach an accuracy of 98.7\%. These results show that the proposed method enables stable ECG monitoring in recordings that include body motion, and that its per-second reliability identifies the erroneous seconds.
\end{abstract}


\section{Introduction}

\IEEEPARstart{T}{he} electrocardiogram (ECG) records the electrical activity of the heart and is a basic tool for checking heart health in clinical practice. It reflects the heart rate, rhythm, and conduction of the heart and provides information on its physiological condition~\cite{siontis2021artificial}. Wearable devices further extend the ECG from a short recording in the clinic to continuous monitoring in daily life, making long-term observation of the 	heart possible~\cite{wang2026non}. At present, both clinical and wearable ECG devices record the ECG through electrodes attached to the skin~\cite{meziane2025comparative}. However, wearing electrodes for a long time can irritate the skin and cause discomfort, and electrodes are hard to use on people whose skin should not be touched, such as burn patients and newborns~\cite{liu2024cross,zhao2026multi,zhou2024skin}. Therefore, contactless methods for ECG measurement are needed to support long-term and continuous heart monitoring.

Among contactless sensing techniques, frequency-modulated continuous-wave (FMCW) radar has been widely studied for vital sign monitoring~\cite{yuan2025state}, as it is insensitive to lighting conditions and raises fewer privacy concerns~\cite{liu2023mmrh}. By measuring the phase of the echoes reflected from the chest wall, the radar can detect even the small chest motion caused by each heartbeat~\cite{wang2024novel}. Previous studies have shown that the cardiac motion measured in this way is closely related to the ECG, which makes it possible to infer the ECG from radar signals~\cite{dong2019doppler,wu2023contactless}. However, the radar captures the mechanical activity of the heart, whereas the ECG records its electrical activity. The relationship between the two is complex and varies across individuals~\cite{lu2024dual}, so it is difficult to describe with an explicit model~\cite{chen2022contactless}. Deep learning offers an alternative, as it can learn the mapping from radar signals to the ECG directly from paired data, and it has achieved promising reconstruction performance~\cite{wu2023contactless,jin2025reconstructing}.

Most existing methods reconstruct the ECG from radar signals in two steps, in which the cardiac signal is first extracted from the radar echoes and then mapped to the ECG by a neural network~\cite{jin2025reconstructing,zhao2026multi}. For signal extraction, Liu \textit{et al.}~\cite{liu2024cross} selected several range bins according to their signal correlation and averaged them, Kong \textit{et al.}~\cite{kong2026toward} selected the beamformed locations with the highest power ratio in the respiratory frequency band, and Zhang \textit{et al.}~\cite{zhang2025high} proposed a cardio-focusing and tracking algorithm that tracks the point with the highest signal-to-noise ratio. For ECG reconstruction, Zhang \textit{et al.}~\cite{zhang2025radarode} proposed a multitask framework, radarODE-MTL, which learns the ECG waveform, R-peak locations, and peak-to-peak intervals jointly in one network, and Liu \textit{et al.}~\cite{liu2024cross} proposed a cascade framework in which detected ECG events assist waveform reconstruction. However, both steps still have limitations. The extraction methods keep only one or a few locations selected by handcrafted criteria~\cite{ukai2026multi}, or average several locations into a single signal, so the phase differences between scattering points on the chest are lost. When the subject moves, the chest shifts across range bins, which makes these locations more difficult to determine~\cite{chen2025vehicle,wu2026skeletonhr}. This degrades the cardiac signal passed to the network. The reconstruction networks themselves couple heartbeat detection with waveform reconstruction. Heartbeat detection relies on the context of neighboring beats, whereas waveform reconstruction depends on precise local timing, so this coupling may cause interference between the two tasks~\cite{zhang2025radarode}. In addition, even with improved accuracy, errors in the reconstructed ECG cannot be completely avoided, and it remains necessary to determine when the output can be trusted.

Existing studies mainly assess the reliability of the output from the perspective of signal quality~\cite{rakshit2025multilevel,fusco2024deep}. Li \textit{et al.}~\cite{li2025cuheart} proposed a multi-factor signal quality evaluation method to select high-quality signals after beamforming. Gong \textit{et al.}~\cite{gong2026multi} proposed an unsupervised method that assigns a quality score to radio-frequency vital sign signals in each 1-s window. Lu \textit{et al.}~\cite{lu2026contactless} used an amplitude threshold of 0.2~mV to remove low-amplitude segments of the reconstructed ECG during overnight monitoring. These methods are effective in removing low-quality data. However, they mainly focus on the quality of the input signal or rely on a fixed threshold, and the correctness of the reconstructed ECG itself has received less attention. In addition, most studies evaluate the reconstruction performance by the average correlation coefficient or error over all data~\cite{zhang2025radarode,zhang2025high,liu2024cross}. In contrast, ECG analysis algorithms in medical devices are usually evaluated by beat-by-beat comparison with reference annotations~\cite{aami_ec57}, which shows whether each beat is correct. How to use this idea to estimate the reliability of the reconstructed ECG at each moment remains an open problem.

To address these problems, this article proposes a reliability-aware method for ECG reconstruction from FMCW radar. The method reconstructs a continuous ECG directly from raw radar signals and, for each second of the output, provides the probability that the result is reliable. The main contributions of this work are summarized as follows.

\begin{enumerate}
    \item An end-to-end dual-branch network is proposed, which outputs the ECG waveform and a beat probability, from which the heartbeat locations are obtained, directly from raw radar signals. The front end tracks the chest and samples multiple points on it. The waveform branch reconstructs the ECG, while the beat branch takes the features of the waveform branch as input to detect heartbeats, thereby decoupling waveform reconstruction from heartbeat detection.
    \item Following the beat-by-beat comparison principle commonly used in medical devices, a per-second reliability estimation method is proposed. It combines three pieces of evidence from the network's own outputs, namely detection confidence, missed-beat evidence, and interval deviation, into a calibrated probability that each second of the reconstructed ECG is reliable.
    \item Five-fold cross-validation on 140 recordings from seven subjects sitting still or leaning forward shows a per-second accuracy of 99.8\% in the seconds without body motion, and all 28 erroneous seconds fall within the 5\% of these seconds with the lowest estimated reliability. In the seconds with body motion, the per-second accuracy is 74.8\%, and the seconds with an estimated reliability of at least 0.9 (about 40\% of them) achieve an accuracy of 98.7\%.
\end{enumerate}

The rest of this article is organized as follows. Section~\ref{sec:method} presents the proposed method, Sections~\ref{sec:experiments} and~\ref{sec:results} describe the experimental setup and results, Section~\ref{sec:discussion} discusses the limitations, and Section~\ref{sec:conclusion} concludes the article.

\section{Methods}
\label{sec:method}
\subsection{Main Framework}
\label{sec:overview}

\begin{figure*}[!t]
\centering
\includegraphics[width=\textwidth]{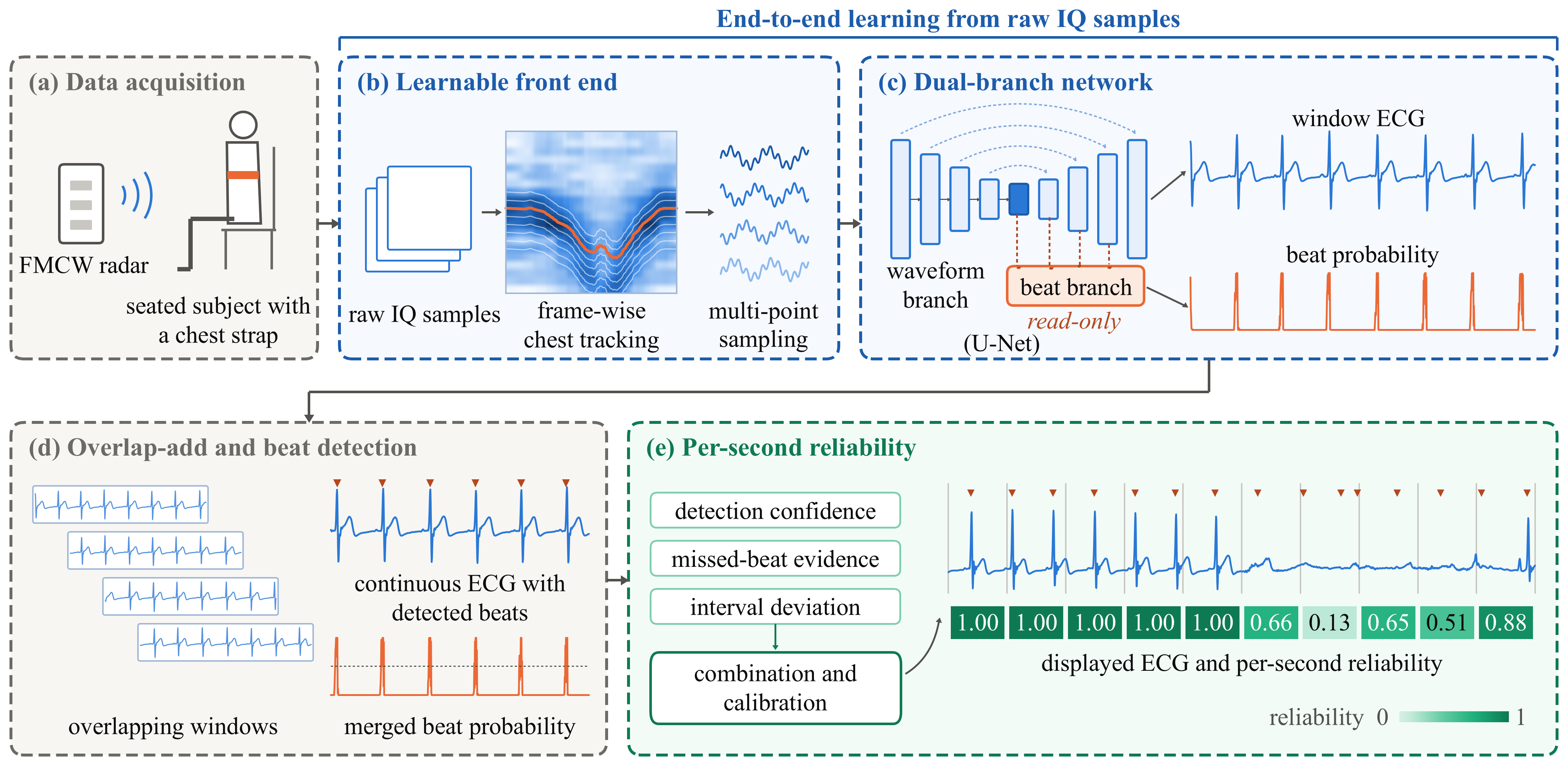}
\caption{Overview of the proposed system.}
\label{fig:overview}
\end{figure*}

The proposed system reconstructs a continuous ECG from the raw in-phase and quadrature (IQ) samples of an FMCW radar and estimates the reliability of each second of the output. Its processing flow is shown in Fig.~\ref{fig:overview}. Specifically, the raw IQ samples are divided into overlapping windows, and a learnable front end extracts the chest signals from each window. A dual-branch network then reconstructs the ECG of each window and estimates the beat probability. Finally, the window outputs are merged into a continuous ECG, and each second is assigned a calibrated reliability. The following subsections describe these steps in detail.

\subsection{FMCW Radar Signal Model}
\label{sec:signal}

Consider a subject seated in front of the radar. In frame $m$, a scatterer on the chest wall is located at the range
\begin{equation}
d[m]=d_0+d_{\mathrm{r}}[m]+d_{\mathrm{h}}[m]+d_{\mathrm{b}}[m],
\label{eq:range}
\end{equation}
where $d_0$ denotes the mean range, and $d_{\mathrm{r}}[m]$, $d_{\mathrm{h}}[m]$, and $d_{\mathrm{b}}[m]$ denote the displacements induced by respiration, the heartbeat, and body movement such as a forward lean, respectively. 

The radar transmits linear chirps with start frequency $f_c$ and slope $S$, and the in-phase and quadrature components of the intermediate-frequency (IF) signal are sampled $N$ times per chirp by an analog-to-digital converter (ADC) at the rate $f_{\mathrm{ADC}}$~\cite{paterniani2023radar}. The chirps are repeated in frames at the frame rate $f_s$, and the chirps of each virtual channel within a frame are summed into a single IF chirp. The IF sample $n$ of virtual channel $v$ in frame $m$ can then be written as
\begin{equation}
x_{n,v}[m]=a_v\exp\!\Big[j\Big(2\pi f_{\mathrm{IF}}[m]\,\frac{n}{f_{\mathrm{ADC}}}+\phi_{\mathrm{IF}}[m]\Big)\Big],
\label{eq:if}
\end{equation}
where
\begin{equation*}
\left\{
\begin{aligned}
f_{\mathrm{IF}}[m]&=\frac{2S\,d[m]}{c},\\
\phi_{\mathrm{IF}}[m]&=\frac{4\pi d[m]}{\lambda}
\end{aligned}
\right.
\end{equation*}
are the frequency and phase of the IF signal, $a_v$ is the complex amplitude of virtual channel $v$, which depends on the reflectivity and the direction of the scatterer, $n=0,\dots,N-1$ and $v=1,\dots,V$ index the fast-time samples and the virtual channels, $c$ is the speed of light, $\lambda=c/f_c$ is the wavelength, and $j$ is the imaginary unit.

Substituting~\eqref{eq:range} into $\phi_{\mathrm{IF}}[m]$ gives
\begin{equation}
\phi_{\mathrm{IF}}[m]=\frac{4\pi d_0}{\lambda}+\frac{4\pi\big(d_{\mathrm{r}}[m]+d_{\mathrm{b}}[m]\big)}{\lambda}+\frac{4\pi d_{\mathrm{h}}[m]}{\lambda},
\label{eq:phase}
\end{equation}
which shows that the phase of the raw IQ samples $x_{n,v}[m]$ contains the component $4\pi d_{\mathrm{h}}[m]/\lambda$ caused by the heartbeat. As the heartbeat displacement follows the electrical activation of the heart after an electromechanical delay~\cite{taebi2019recent}, this component carries the timing of each cardiac cycle. The network described in Section~\ref{sec:network} therefore reconstructs the ECG directly from these samples.
\subsection{Network Architecture and Training}
\label{sec:network}

The proposed network consists of a learnable front end and a dual-branch back end, which are trained jointly. The front end performs a learnable range transform and beamforming and tracks the chest frame by frame. In the back end, a waveform branch reconstructs the ECG, and a read-only beat branch detects the heartbeats from the features of the waveform branch. Each part is described below.

\subsubsection{Learnable Front End}
\label{sec:frontend_method}
The front end converts the raw IQ samples into chest signals for the back end through learnable range, beamforming, and tracking layers.

The raw IQ samples $x_{n,v}[m]$ are divided by a sliding window of $L$ frames with a hop of $H$ frames. Each window $\mathbf{X}_w\in\mathbb{C}^{N\times V\times L}$ of $N$ fast-time samples, $V$ channels, and $L$ frames forms one network input.

In each frame $m$ of window $w$, the range layer maps the fast-time samples of every channel to $N_r$ range bins,
\begin{equation}
z_{r,v}[m]=\sum_{n=0}^{N-1}F_{r,n}\,x_{n,v}[m],\qquad r=1,\dots,N_r,
\label{eq:range_tf}
\end{equation}
where $z_{r,v}[m]$ is the range profile of channel $v$. The weights $F_{r,n}$ are initialized with the Blackman--Harris-windowed discrete Fourier transform coefficients of the range bins covering the subject and are updated during training~\cite{zhao2023cubelearn}.
The beamforming layer then combines the $V$ channels into $B$ beams,
\begin{equation}
u_{r,b}[m]=\frac{1}{\rho_w}\sum_{v=1}^{V}W_{b,v}\,z_{r,v}[m],\qquad b=1,\dots,B,
\label{eq:frontend}
\end{equation}
where $W_{b,v}$ are learnable complex weights, and $\rho_w$ is the root-mean-square value of $z_{r,v}[m]$ over all range bins, channels, and frames of window $w$, which removes the dependence on the received power.

Body movement shifts the chest across range bins within a window, so the tracking layer estimates the chest range $d[m]$ in~\eqref{eq:range} in every frame. It applies a spatial soft-argmax~\cite{levine2016end} to learnable scores of the short-time power of $u_{r,b}[m]$, which is averaged over 0.5~s after removal of the static reflections~\cite{paterniani2023radar},
\begin{equation}
\begin{aligned}
\alpha_r[m]&=\operatorname*{softmax}_{r}\Big(\sum_{b=1}^{B}\omega_b\ln P_{r,b}[m]+\beta_r\Big),\\
\hat{r}[m]&=\sum_{r=1}^{N_r}r\,\alpha_r[m],
\end{aligned}
\label{eq:track}
\end{equation}
where $P_{r,b}[m]$ is this short-time power, $\omega_b$ and $\beta_r$ are learnable beam weights and range priors, $\alpha_r[m]$ is the attention over the range bins, and $\hat{r}[m]$ is the tracked chest range in units of range bins.

Around the tracked range, the beams are sampled in every frame at $N_p$ points with fixed range offsets, using linear interpolation between range bins, so that the sampled points cover different parts of the chest.
After sigmoid gating, a $1\times1$ convolution maps their real and imaginary parts to the chest signals $\mathbf{X}_{\mathrm{c},w}\in\mathbb{R}^{C_0\times L}$ of $C_0$ channels, which are passed to the back end.

\subsubsection{Dual-Branch Back End}
\label{sec:backend_method}
\begin{figure}[!t]
\centering
\includegraphics[width=\columnwidth]{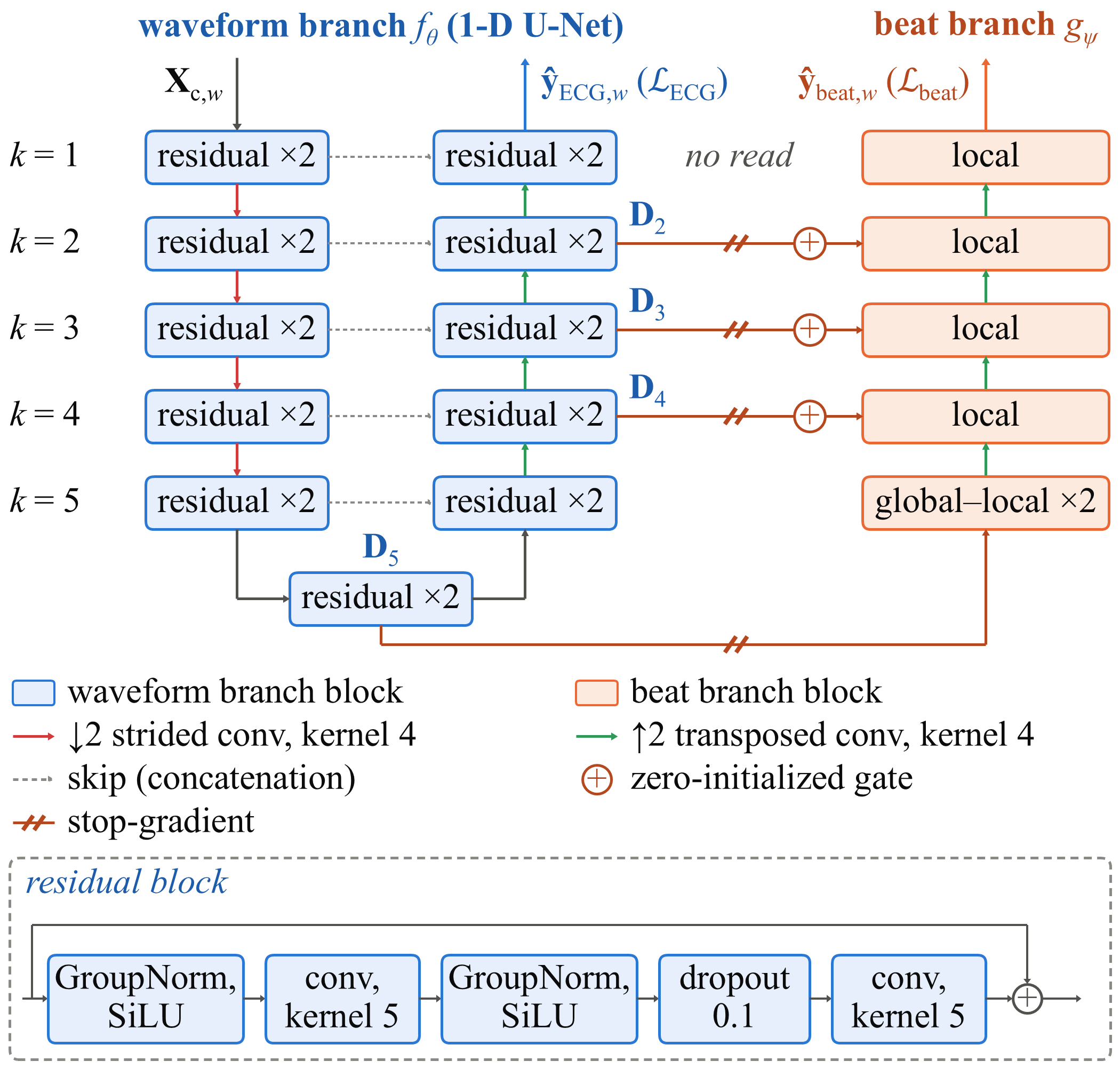}
\caption{Architecture of the dual-branch back end. The dashed box shows the residual block.}
\label{fig:network}
\end{figure}

Considering that waveform reconstruction requires precise timing whereas heartbeat detection requires the context of neighboring beats, we design a dual-branch back end, in which a waveform branch reconstructs the ECG and a read-only beat branch detects the heartbeats.
The structure of the back end is shown in Fig.~\ref{fig:network}.

The waveform branch $f_{\theta}$ is a one-dimensional U-Net~\cite{ronneberger2015u} with residual blocks~\cite{he2016deep}.
We adopt the U-Net because its encoder aggregates the context of several beats at reduced frame rates while its skip connections keep the precise timing of each wave, both of which ECG reconstruction requires.
It maps the chest signals to the window ECG
\begin{equation}
\hat{\mathbf{y}}_{\mathrm{ECG},w}=f_{\theta}(\mathbf{X}_{\mathrm{c},w}),
\label{eq:waveform}
\end{equation}
where $\hat{\mathbf{y}}_{\mathrm{ECG},w}\in\mathbb{R}^{L}$.

The beat branch $g_{\psi}$ follows ladder side networks~\cite{sung2022lst} and reads the features $\mathbf{D}_{k,w}$ of the waveform branch at level $k$, marked in Fig.~\ref{fig:network}, through the stop-gradient operator $\operatorname{sg}(\cdot)$, so that the front end and the waveform branch are trained only by the reconstruction loss.

To detect each beat in the context of its neighbors, the branch first applies the global--local blocks of SepReformer~\cite{shin2024separate}, whose attention spans the whole window, to the bottleneck features $\mathbf{D}_{5,w}$.
It then restores the frame rate through local blocks and adds $\mathbf{D}_{4,w}$, $\mathbf{D}_{3,w}$, and $\mathbf{D}_{2,w}$ through gates initialized to zero~\cite{bachlechner2021rezero}, so that the finer features refine the beat timing.
A $1\times1$ convolution and a sigmoid function $\sigma(\cdot)$ finally give the beat probability of each frame,
\begin{equation}
\hat{\mathbf{y}}_{\mathrm{beat},w}=\sigma\Big(g_{\psi}\big(\operatorname{sg}(\mathbf{D}_{5,w}),\dots,\operatorname{sg}(\mathbf{D}_{2,w})\big)\Big),
\label{eq:sg}
\end{equation}
where $\hat{\mathbf{y}}_{\mathrm{beat},w}\in(0,1)^{L}$.

\subsubsection{Objective Function}
The network is trained with an ECG loss on the window ECG and a beat loss on the beat probability,
\begin{equation}
\mathcal{L}=\mathcal{L}_{\mathrm{ECG}}+0.05\,\mathcal{L}_{\mathrm{beat}},
\label{eq:loss}
\end{equation}
where
\begin{equation}
\begin{aligned}
\mathcal{L}_{\mathrm{ECG}}&=\eta_{\mathrm{d}}\big[\operatorname{MSE}(\hat{\mathbf{y}}_{\mathrm{ECG},w},\mathbf{y}_{\mathrm{ECG},w})\\
&\qquad+\operatorname{MSE}(\nabla\hat{\mathbf{y}}_{\mathrm{ECG},w},\nabla\mathbf{y}_{\mathrm{ECG},w})\big]\\
&\quad+0.1\big[1-\operatorname{corr}(\hat{\mathbf{y}}_{\mathrm{ECG},w},\mathbf{y}_{\mathrm{ECG},w})\big],\\
\mathcal{L}_{\mathrm{beat}}&=\operatorname{BCE}\big(\operatorname{MaxPool}_{\pm 50\,\mathrm{ms}}(\hat{\mathbf{y}}_{\mathrm{beat},w}),\,\mathbf{y}_{\mathrm{beat},w}\big),
\end{aligned}
\label{eq:loss_terms}
\end{equation}
in which MSE is the mean squared error, $\mathbf{y}_{\mathrm{ECG},w}$ is the reference ECG of the window, $\mathbf{y}_{\mathrm{beat},w}\in\{0,1\}^{L}$ marks its R-peak frames, $\nabla$ is the first difference, and $\eta_{\mathrm{d}}$ is a weight.

The correlation term is the negative Pearson loss~\cite{yu2019remote}, and $\mathcal{L}_{\mathrm{beat}}$ is a shift-tolerant weighted binary cross-entropy (BCE)~\cite{foscarin2024beat}, whose max-pooling tolerates the variable electromechanical delay between the chest motion and the R peak~\cite{taebi2019recent}.
The window outputs are then merged into continuous sequences in Section~\ref{sec:reliability}.
\subsection{Continuous Output and Per-Second Reliability}
\label{sec:reliability}

This subsection describes how the system constructs a continuous output from the window outputs and estimates the reliability $p[s]$ of each second.

For the window outputs $\hat{y}_{\mathrm{ECG},w}[m]$ and $\hat{y}_{\mathrm{beat},w}[m]$, we obtain the continuous ECG $\hat{y}_{\mathrm{ECG}}[m]$ and beat probability $\hat{y}_{\mathrm{beat}}[m]$ by weighted overlap-add~\cite{crochiere1980weighted}, and the beat log-odds $\ell[m]$ by merging $\operatorname{logit}(\hat{y}_{\mathrm{beat},w}[m])$ in the same way.
Each frame is finalized after a fixed delay $\Delta$, which gives a continuously scrolling waveform.

Following the beat-by-beat comparison of ECG analysis in medical devices~\cite{aami_ec57,iec60601_2_47}, a displayed second $s$ is judged correct, $o[s]=1$, if its detected beats and the reference R peaks are paired one to one within a tolerance of 150~ms.
The errors of a displayed second therefore fall into three types, namely spurious, missed, and misplaced beats, and we compute an evidence term for each type from the network outputs,
\begin{align}
I_1[s]&=\min_{\hat{m}\in\mathcal{D}_s\cap\mathcal{M}_s}\ \max_{|m-\hat{m}|\le 50\,\mathrm{ms}}\ell[m], \label{eq:i1}\\
I_2[s]&=\max_{m\in\mathcal{M}_s,\ \min_{\hat{m}\in\mathcal{D}_s}|m-\hat{m}|>150\,\mathrm{ms}}\ell[m], \label{eq:i2}\\
I_3[s]&=\max\Big\{0,\ \max_{\hat{m}_k\in\mathcal{D}_s\cap\mathcal{M}_s}\Big|\ln\frac{\hat{m}_k-\hat{m}_{k-1}}{\mathrm{RR}_{\mathrm{ref}}}\Big|,\nonumber\\
&\qquad\qquad\ln\frac{m_{\mathrm{end}}-\max\mathcal{D}_s}{\mathrm{RR}_{\mathrm{ref}}}\Big\}, \label{eq:i3}
\end{align}
where $\mathcal{D}$ is the set of beats detected on $\hat{y}_{\mathrm{beat}}[m]$, $\mathcal{M}_s$ is the set of frames in second $s$, $\mathcal{D}_s$ contains the beats of $\mathcal{D}$ before the end of the second, $\mathrm{RR}_{\mathrm{ref}}$ is the median of the recent beat intervals, and $m_{\mathrm{end}}$ is the end frame of the second.
For an empty set, $I_1[s]$, $I_2[s]$, and $I_3[s]$ take $\ell_{\max}$, $-\ell_{\max}$, and 0, where $\ell_{\max}=\ln[(1-10^{-4})/10^{-4}]$ bounds the log-odds, and $\mathrm{RR}_{\mathrm{ref}}$ is set to 0.8~s when fewer than two beats are available.

The detection confidence $I_1[s]$ is the peak log-odds of the weakest detected beat in the second, and a lower value indicates a higher likelihood of a spurious beat.
The missed-beat evidence $I_2[s]$ is the largest log-odds away from the detected beats, and a higher value indicates a higher likelihood of a missed beat.
The interval deviation $I_3[s]$ is the largest log deviation of the beat intervals from the recent rhythm $\mathrm{RR}_{\mathrm{ref}}$, which rises with the shortened and lengthened intervals caused by a misplaced beat, and its last term includes the interval that is still open, so that a missed beat is reflected before the next beat appears.

The three evidence terms are combined by logistic regression into a score $\zeta[s]$ with coefficients $\nu_0$ and $\boldsymbol{\nu}$, which is calibrated into $p[s]$ by the Venn--Abers method~\cite{vovk2015large} with the isotonic regressions $g_0$ and $g_1$.
The calibration makes $p[s]$ match the observed accuracy of the seconds with the same score, so that $p[s]$ can be interpreted directly as the probability that the second is correct.
The regression and the calibration are fitted on the validation recordings and are then applied to the network outputs during monitoring.
The complete computation is given in Algorithm~\ref{alg:reliability}.

\begin{algorithm}[!t]
\renewcommand{\algorithmicrequire}{\textbf{Input:}}
\renewcommand{\algorithmicensure}{\textbf{Output:}}
\caption{Continuous Output and Per-Second Reliability}
\label{alg:reliability}
\begin{algorithmic}[1]
\REQUIRE window outputs of the network, ECG $\hat{y}_{\mathrm{ECG},w}[m]$ and beat probability $\hat{y}_{\mathrm{beat},w}[m]$
\item[] \textbf{Stage 1: Continuous output}
\STATE Hann weight on the last $\Delta$ frames of each window, 0 elsewhere\newline
\hspace*{1em}$h[t]\gets\tfrac{1}{2}[1-\cos(2\pi(t+\tfrac{1}{2})/L)]$, $L-\Delta\le t<L$
\STATE Normalized weight of window $w$ at frame $m$\newline
\hspace*{1em}$h_w[m]\gets h[m-wH]\big/\sum_{w'}h[m-w'H]$
\STATE Continuous ECG by weighted overlap-add\newline
\hspace*{1em}$\hat{y}_{\mathrm{ECG}}[m]\gets\sum_w h_w[m]\,\hat{y}_{\mathrm{ECG},w}[m]$
\STATE Continuous beat probability\newline
\hspace*{1em}$\hat{y}_{\mathrm{beat}}[m]\gets\sum_w h_w[m]\,\hat{y}_{\mathrm{beat},w}[m]$
\STATE Continuous beat log-odds\newline
\hspace*{1em}$\ell[m]\gets\sum_w h_w[m]\operatorname{logit}(\hat{y}_{\mathrm{beat},w}[m])$
\STATE Beats detected on the merged beat probability\newline
\hspace*{1em}$\mathcal{D}\gets$ peaks of $\hat{y}_{\mathrm{beat}}[m]$ above 0.5, ${\ge}\,0.2$~s apart
\item[] \textbf{Stage 2: Per-second reliability}
\FOR{each second $s$ ending at frame $m_{\mathrm{end}}$}
\STATE Beats detected before the end of the second\newline
\hspace*{1em}$\mathcal{D}_s\gets\{\hat{m}\in\mathcal{D}\mid\hat{m}<m_{\mathrm{end}}\}$
\STATE Recent rhythm from the intervals in the last $L$ frames\newline
\hspace*{1em}$\mathrm{RR}_{\mathrm{ref}}\gets\operatorname{median}\{\hat{m}_k-\hat{m}_{k-1}\mid\hat{m}_{k-1}\ge m_{\mathrm{end}}-L\}$
\STATE Evidence terms of the second\newline
\hspace*{1em}$\mathbf{I}[s]\gets[I_1[s],I_2[s],I_3[s]]^{\top}$ by \eqref{eq:i1}--\eqref{eq:i3}
\STATE Score of the logistic regression\newline
\hspace*{1em}$\zeta[s]\gets\nu_0+\boldsymbol{\nu}^{\top}\mathbf{I}[s]$
\STATE Isotonic regressions of the Venn--Abers calibrator\newline
\hspace*{1em}$p_0\gets g_0(\zeta[s])$, $p_1\gets g_1(\zeta[s])$
\STATE Reliability of the second\newline
\hspace*{1em}$p[s]\gets p_1/(1-p_0+p_1)$
\ENDFOR
\ENSURE continuous ECG $\hat{y}_{\mathrm{ECG}}[m]$, detected beats $\mathcal{D}$, and reliability $p[s]$ of each second
\end{algorithmic}
\end{algorithm}

\section{Dataset and Experimental Settings}
\label{sec:experiments}

This section describes the data collection, the preprocessing and partitioning of the data with the training settings, and the evaluation metrics.

\subsection{Data Collection}
\label{sec:collection}

\begin{figure}[!t]
\centering
\includegraphics[width=\columnwidth]{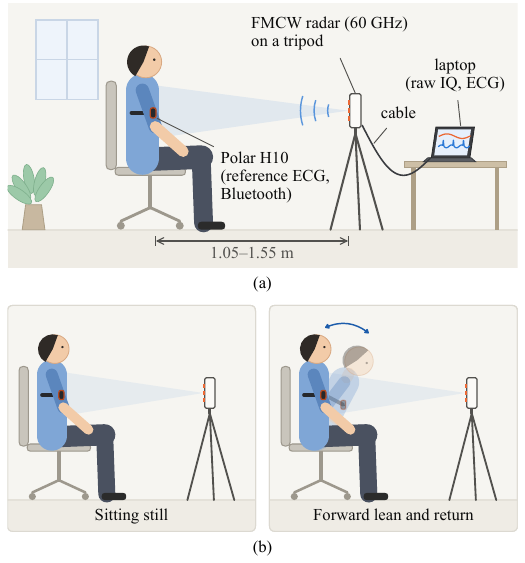}
\caption{Data collection setup. (a) Office scene. (b) Recording protocols of sitting still and of forward lean and return.}
\label{fig:setup}
\end{figure}

The acquisition system consisted of an FMCW radar and a reference ECG sensor. The radar was an IWR6843ISK-ODS (Texas Instruments) with three transmit (TX) and four receive (RX) antennas in time-division multiplexing (TDM), configured as listed in Table~\ref{tab:radar}, and its raw ADC samples were streamed to a laptop through a DCA1000EVM capture board. The reference ECG was recorded with a Polar H10 chest strap (Polar Electro, Finland), which is widely used as a reference sensor in heart monitoring studies~\cite{wang2021using,liao2026passive} and sends a single-channel ECG at about 130~Hz to the same laptop via Bluetooth. Fig.~\ref{fig:setup}(a) shows the setup in an office, where the subject sat on a chair facing the radar, which was mounted on a tripod at chest height, 1.05--1.55~m in front of the subject.

The experiment was approved by the Engineering and Physical Sciences Faculty Research Ethics Committee of the University of Leeds (EPS FREC 1545), and all subjects gave written informed consent. Seven healthy adults in sinus rhythm (four males and three females, aged 25--30 years) participated, and each subject completed 20 recordings of 120~s, giving 140 recordings (Fig.~\ref{fig:setup}(b)). In the 10 still recordings, the subject sat naturally without instructed movements. The other 10 recordings imitated the random posture adjustments made after prolonged sitting, in which the subject leaned forward and returned upright at random times without a prescribed number.

\begin{table}[!t]
\centering
\caption{Radar Configuration}
\label{tab:radar}
\renewcommand{\arraystretch}{1.2}
\begin{tabular*}{\columnwidth}{@{\extracolsep{\fill}}lcc@{}}
\toprule
Parameter & Symbol & Value\\
\midrule
Start frequency & $f_c$ & 60~GHz\\
Frequency slope & $S$ & 146.5~MHz/$\mu$s\\
Idle time & -- & 7~$\mu$s\\
Ramp end time & -- & 24~$\mu$s\\
ADC samples per chirp & $N$ & 256\\
ADC sampling rate & $f_{\mathrm{ADC}}$ & 12.5~MS/s\\
Sampled bandwidth & -- & 3.0~GHz\\
Virtual channels (TX $\times$ RX) & $V$ & $3\times4=12$ (TDM)\\
Chirps per transmitter and frame & -- & 4\\
Frame rate & $f_s$ & 200~Hz\\
\bottomrule
\end{tabular*}
\end{table}

\subsection{Data Preprocessing, Partitioning, and Training}
\label{sec:preprocessing}

The radar and the reference ECG were synchronized by their timestamps, and the clock offset and drift of the H10 were corrected using the arrival times of its Bluetooth packets. The reference ECG was zero-phase band-pass filtered at 0.5--40~Hz~\cite{gulizia2017anmco,chowdhury2024ecg} and resampled to the radar frame rate by cubic-spline interpolation. Its R peaks were detected with NeuroKit2~\cite{makowski2021neurokit2} and checked against the R--R intervals recorded by the H10, which agreed with 99.99\% of them within 20~ms. For training, the reference ECG of each window was shifted by its median and scaled by its median R-peak amplitude.

The 140 recordings were evaluated by five-fold cross-validation. Each fold contained two still and two lean recordings of every subject, so that the test recordings were new recordings of the subjects in the training set. In each round, one fold was used for testing, the next fold for validation, and the remaining three for training. The validation fold was used for early stopping and for fitting the logistic regression and the calibrator in Section~\ref{sec:reliability}.

The range layer covers 0.70--1.65~m, the beamforming layer forms $B=16$ beams, $N_p=8$ points are sampled at offsets from $-25$ to $+10$~cm, and the chest signals have $C_0=32$ channels. The five levels of both branches have 48, 64, 96, 128, and 192 channels. The windows have $L=1000$ frames (5~s), a hop of $H=200$ frames (1~s), and a merging delay of $\Delta=800$ frames (4~s), and the weight $\eta_{\mathrm{d}}$ computed from the training data of each fold is 2.54--2.67. The network was implemented in PyTorch 2.11 and trained on an NVIDIA RTX 4060 Laptop GPU. It was optimized by AdamW with a learning rate of $10^{-3}$ and a batch size of 32 for at most 80 epochs, and each training window was rotated by a random phase for data augmentation.

\subsection{Evaluation Metrics}
\label{sec:metrics}

All metrics are computed on the continuous output. The Pearson correlation coefficient (PCC) is computed over all 16240 test windows, and the per-second metrics over the set $\mathcal{S}$ of 15680 test seconds, which excludes the first and last 4~s of each recording where fewer windows overlap. The PCC is also reported for the still and lean recordings, and the per-second metrics for the calm and motion seconds. A second is a motion second if the trunk tilt measured by the accelerometer of the chest strap deviates from the upright posture by more than $4^{\circ}$ within 1~s of it, and a calm second otherwise.

\subsubsection{Waveform Correlation}
The PCC of each test window is
\begin{equation}
\mathrm{PCC}=\frac{\sum_{m}(\hat{y}_{\mathrm{ECG}}[m]-\hat{\mu})(y_{\mathrm{ECG}}[m]-\mu)}{\sqrt{\sum_{m}(\hat{y}_{\mathrm{ECG}}[m]-\hat{\mu})^{2}\sum_{m}(y_{\mathrm{ECG}}[m]-\mu)^{2}}},
\label{eq:cc}
\end{equation}
where the sums run over the $L$ frames of the window, $y_{\mathrm{ECG}}[m]$ is the reference ECG, and $\hat{\mu}$ and $\mu$ are the means of the two signals over the window. The median over the windows is reported.

\subsubsection{Heartbeat Detection}
The detected beats are paired with the reference R peaks as in Section~\ref{sec:reliability}, following ANSI/AAMI EC57~\cite{aami_ec57}. With TP, FN, and FP the numbers of paired beats, missed beats, and extra detections, the sensitivity, the positive predictivity, and the per-second accuracy are
\begin{equation}
\begin{gathered}
\mathrm{Se}=\frac{\mathrm{TP}}{\mathrm{TP}+\mathrm{FN}},\quad
{+}\mathrm{P}=\frac{\mathrm{TP}}{\mathrm{TP}+\mathrm{FP}},\\
\mathrm{Acc}=\frac{1}{|\mathcal{S}|}\sum_{s\in\mathcal{S}}o[s],
\end{gathered}
\label{eq:det}
\end{equation}
where $o[s]=1$ if second $s$ is correct as defined in Section~\ref{sec:reliability}.

\subsubsection{Per-Second Reliability}
The discrimination of $p[s]$ between the correct and wrong seconds is measured by the area under the receiver operating characteristic curve (AUROC), and its calibration by the expected calibration error (ECE)~\cite{naeini2015obtaining},
\begin{equation}
\mathrm{ECE}=\sum_{i=1}^{10}\frac{|\mathcal{S}_i|}{|\mathcal{S}|}\big|\mathrm{acc}(\mathcal{S}_i)-\mathrm{conf}(\mathcal{S}_i)\big|,
\label{eq:ece}
\end{equation}
where $\mathcal{S}_i$ contains the seconds whose $p[s]$ falls in the $i$th of ten equal-width bins, and $\mathrm{acc}(\mathcal{S}_i)$ and $\mathrm{conf}(\mathcal{S}_i)$ are their accuracy and mean $p[s]$.
For a threshold $\tau$, the seconds with $p[s]\ge\tau$ are accepted, their fraction gives the coverage, and the selective risk and the generalized risk are~\cite{traub2024overcoming}
\begin{align}
\mathrm{Selective\ Risk}(\tau)&=\frac{\sum_{s\in\mathcal{S}}(1-o[s])\,\mathbb{I}(p[s]\ge\tau)}{\sum_{s\in\mathcal{S}}\mathbb{I}(p[s]\ge\tau)}, \label{eq:risk}\\
\mathrm{Generalized\ Risk}(\tau)&=\frac{1}{|\mathcal{S}|}\sum_{s\in\mathcal{S}}(1-o[s])\,\mathbb{I}(p[s]\ge\tau), \label{eq:grisk}
\end{align}
where $\mathbb{I}(\cdot)$ is the indicator function. The selective risk is the error rate of the accepted seconds and forms the risk--coverage curve against the coverage, and the area under the generalized risk--coverage curve is denoted as AUGRC.

\subsubsection{Statistics}
Differences between methods are tested by a paired bootstrap over recordings with 10000 resamples and are called significant when the 95\% confidence interval excludes zero. For the module ablation, a Bonferroni correction over its nine comparisons is applied.

\section{Results}
\label{sec:results}
This section first reports the overall performance, then examines the design of the dual-branch network through ablation studies, evaluates the per-second reliability, and finally analyzes the deployment in terms of the personal data requirement and the real-time continuous output. In each comparison, only the examined part is changed.
\subsection{Overall Performance}
\label{sec:overall}

\begin{figure*}[!t]
\centering
\includegraphics[width=\textwidth]{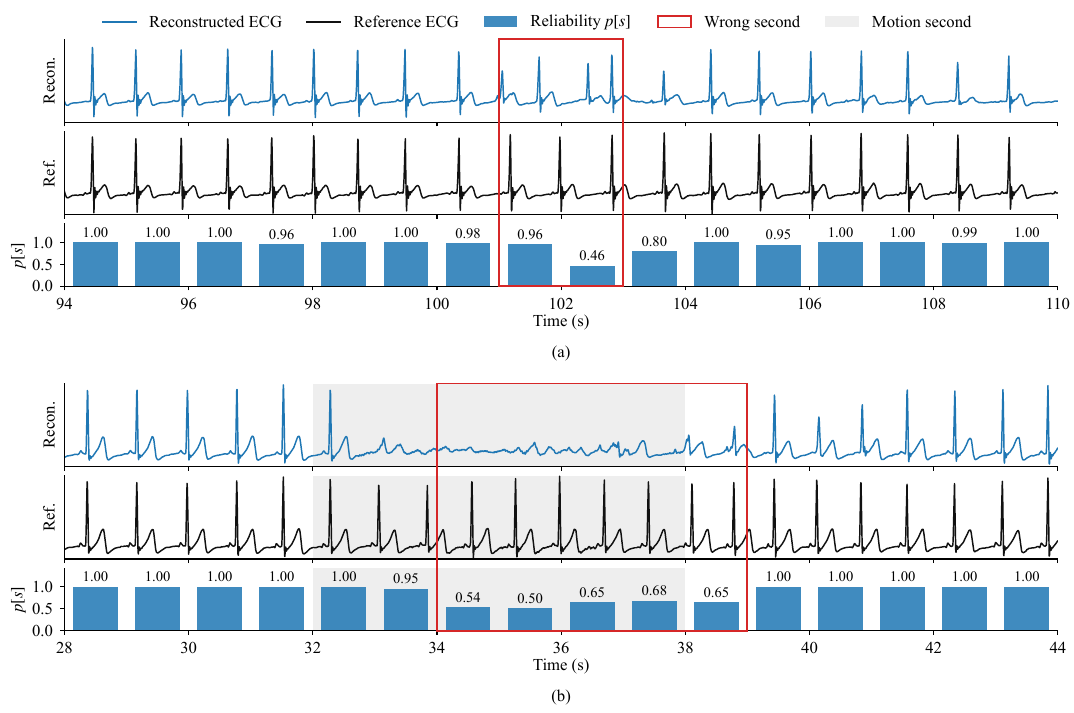}
\caption{Examples of the continuous output. (a) Still recording. (b) Lean recording. Recon., reconstructed ECG; Ref., reference ECG. The reliability $p[s]$ is computed without the reference ECG.}
\label{fig:examples}
\end{figure*}

\subsubsection{Results of the Proposed System}
\label{sec:subjects}

To evaluate the overall performance of the proposed system, Table~\ref{tab:subjects} lists the results of each subject, and Fig.~\ref{fig:examples} shows examples of the continuous output from a still and a lean recording. As shown in Table~\ref{tab:subjects}, the proposed system achieves good reconstruction performance over all test recordings, with a median correlation of 0.940 on the still recordings and a per-second accuracy of 99.8\% in the calm seconds. The calm-second accuracy exceeds 99\% for every subject, and both Se and +P exceed 95\%, indicating that the system reconstructs the heartbeats accurately and consistently across subjects. On the lean recordings, the system maintains a median correlation of 0.858 and reaches a per-second accuracy of 74.8\% in the motion seconds.

Fig.~\ref{fig:examples} further illustrates the role of the per-second reliability $p[s]$. In the still recording, the reconstructed ECG follows the reference beat by beat, and $p[s]$ stays close to 1 in most seconds. Two adjacent seconds are wrong, with misplaced beats in the first and a spurious detection in the second. The spurious peak has the same shape as a true R peak, and $p[s]$ drops markedly in its second. The $p[s]$ of the second with misplaced beats also falls within the lowest 5\% of the calm seconds. In the lean recording, $p[s]$ drops markedly in the seconds where the motion disrupts the reconstructed beats and recovers once the beats return. These examples show that $p[s]$ decreases in the seconds with reconstruction errors, including errors that are hard to notice in the waveform.

\begin{table}[!t]
\centering
\caption{Performance of the Proposed System for Each Subject}
\label{tab:subjects}
\renewcommand{\arraystretch}{1.2}
\begin{tabular*}{\columnwidth}{@{\extracolsep{\fill}}lcccccc@{}}
\toprule
\multirow{2}{*}{Subject} & \multicolumn{2}{c}{PCC} & \multicolumn{2}{c}{Acc (\%)} & \multirow{2}{*}{Se (\%)} & \multirow{2}{*}{+P (\%)}\\
\cmidrule(lr){2-3}\cmidrule(lr){4-5}
 & Still & Lean & Calm & Motion & & \\
\midrule
S1 & 0.963 & 0.736 & 99.8 & 77.3 & 96.0 & 97.0\\
S2 & 0.924 & 0.830 & 100.0 & 84.2 & 98.7 & 98.4\\
S3 & 0.956 & 0.895 & 99.9 & 79.2 & 98.1 & 98.2\\
S4 & 0.957 & 0.857 & 99.9 & 68.4 & 95.4 & 95.4\\
S5 & 0.882 & 0.868 & 99.8 & 67.1 & 98.2 & 98.0\\
S6 & 0.953 & 0.916 & 99.8 & 78.4 & 98.6 & 99.0\\
S7 & 0.886 & 0.848 & 99.4 & 66.7 & 97.6 & 97.2\\
\midrule
All & 0.940 & 0.858 & 99.8 & 74.8 & 97.4 & 97.5\\
\bottomrule
\end{tabular*}
\end{table}

\subsubsection{Comparison With Published Methods}
\label{sec:comparison}

We reproduced five FMCW radar methods for ECG reconstruction on our dataset, namely ResUnet~\cite{cao2023research}, CAE--CBAM--BiLSTM~\cite{luo2024noncontact}, WaveGRU-Net~\cite{xu2025wavegru}, the variational Wave-U-Net of Bauder and Fathy~\cite{bauder2025advantages}, and CNN--MHA--BiLSTM~\cite{zhao2026multi}. These methods were developed for stationary subjects, so each was reproduced based on its publication and trained and tested on the still recordings with the same data partition and evaluation as the proposed method.

Table~\ref{tab:comparison} shows that the reproduced methods achieve median correlations of 0.42--0.74 on our still recordings, lower than the 0.81--0.95 reported in their publications at distances of 0.4--1.0~m. This decrease is likely related to the way their front ends extract the cardiac component. Four of the methods reduce the radar echo to the phase of a single range bin and separate the cardiac component by fixed filtering, differentiation, or wavelet decomposition. At the larger distances of our recordings, the echo becomes weaker and the cardiac component in this phase becomes weaker relative to respiration and noise, so part of the cardiac information may be lost before it reaches the network. The Wave-U-Net feeds the complex signals of fixed range bins to its network and achieves 0.464, suggesting that the reconstruction depends both on the information retained by the front end and on the ability of the network to extract the cardiac component.

The proposed method addresses both aspects by learning from the raw radar signals. Its front end, which tracks the chest in every frame and keeps the complex signals of several points on the chest, is trained jointly with the network, so that more cardiac information is retained for the reconstruction. Trained on the same still recordings, the proposed method achieves a median correlation of 0.896, which is close to the values reported for existing methods at shorter distances. When trained on all recordings, it achieves 0.940 on the still recordings and 0.858 on the lean recordings, indicating that stable monitoring is maintained in recordings that include body motion.

\begin{table}[!t]
\centering
\caption{Comparison With Published FMCW Radar Methods}
\label{tab:comparison}
\renewcommand{\arraystretch}{1.2}
\begin{tabular*}{\columnwidth}{@{\extracolsep{\fill}}lcccc@{}}
\toprule
\multirow{2}{*}{Method} & \multirow{2}{*}{Distance (m)} & \multicolumn{3}{c}{PCC}\\
\cmidrule(l){3-5}
 & & Reported & Still & Lean\\
\midrule
ResUnet~\cite{cao2023research} & 0.5 & 0.809 & 0.737 & --\\
CAE--CBAM--BiLSTM~\cite{luo2024noncontact} & 0.5 & 0.92 & 0.426 & --\\
WaveGRU-Net~\cite{xu2025wavegru} & 0.4--0.7 & 0.90--0.95 & 0.560 & --\\
Wave-U-Net~\cite{bauder2025advantages} & 0.5 & -- & 0.464 & --\\
CNN--MHA--BiLSTM~\cite{zhao2026multi} & 0.5, 1.0 & 0.925 & 0.416 & --\\
\midrule
Proposed (still) & 1.05--1.55 & -- & 0.896 & --\\
Proposed (all) & 1.05--1.55 & -- & 0.940 & 0.858\\
\bottomrule
\end{tabular*}
\end{table}

\subsection{Ablation Study}
\label{sec:network_results}

This subsection evaluates the proposed design through two ablation studies. In the module ablation, each main module is removed from the complete network in turn to assess its contribution. In the component replacement, the front end, the waveform branch, and the beat branch are each replaced with a commonly used alternative to assess the corresponding design. All other settings are kept the same.

\subsubsection{Module Ablation}
\label{sec:ablation}

The proposed network contains three key modules for coping with body motion, namely the frame-wise tracking and the multi-point sampling in the front end and the read-only beat branch in the back end. We removed each module in turn and retrained the model, and the results are listed in Table~\ref{tab:ablation}.

The frame-wise tracking significantly improves the motion-second accuracy. Without it, each window is sampled at a fixed position, and the motion-second accuracy drops markedly, indicating that the frame-wise tracking keeps the sampled position on the chest during body motion. The multi-point sampling also significantly improves the motion-second accuracy, indicating that the network can combine the cardiac vibrations at different parts of the chest wall~\cite{taebi2019recent} to obtain more robust cardiac information. The read-only beat branch contributes the most. Without it, the accuracy drops significantly in both the calm and the motion seconds, indicating that decoupling heartbeat detection from waveform reconstruction and providing it with the context of the whole window is the key to accurate heartbeat detection.

All three modules significantly reduce the AUGRC, while the PCC changes little, indicating that their effect concentrates on heartbeat detection and its reliability. The complete model achieves the best performance in all metrics, showing that the three modules address the chest displacement within a window, the spatial variation of the cardiac vibration, and the dependence of heartbeat detection on the reconstructed waveform, respectively, and complement each other.

\begin{table}[!t]
\centering
\caption{Module Ablation}
\label{tab:ablation}
\renewcommand{\arraystretch}{1.2}
\setlength{\tabcolsep}{2pt}
\begin{tabular*}{\columnwidth}{@{\extracolsep{\fill}}ccccccc@{}}
\toprule
\multicolumn{2}{c}{Front end} & Back end & \multicolumn{4}{c}{Metrics}\\
\cmidrule(lr){1-2}\cmidrule(lr){3-3}\cmidrule(l){4-7}
Frame-wise & Multi-point & Read-only & \multirow{2}{*}{PCC} & \multicolumn{2}{c}{Acc (\%)} & AUGRC\\
\cmidrule(lr){5-6}
tracking & sampling & beat branch & & Calm & Motion & ($\times10^{-3}$)\\
\midrule
 & \checkmark & \checkmark & 0.910 & 99.68 & 71.09 & 1.51\\
\checkmark & & \checkmark & 0.904 & 99.65 & 70.47 & 1.67\\
\checkmark & \checkmark & & 0.908 & 99.50 & 64.53 & 1.93\\
\checkmark & \checkmark & \checkmark & \textbf{0.911} & \textbf{99.79} & \textbf{74.80} & \textbf{1.16}\\
\bottomrule
\end{tabular*}
\end{table}

\subsubsection{Component Replacement}
\label{sec:replacement}

\begin{figure}[!t]
\centering
\includegraphics[width=\columnwidth]{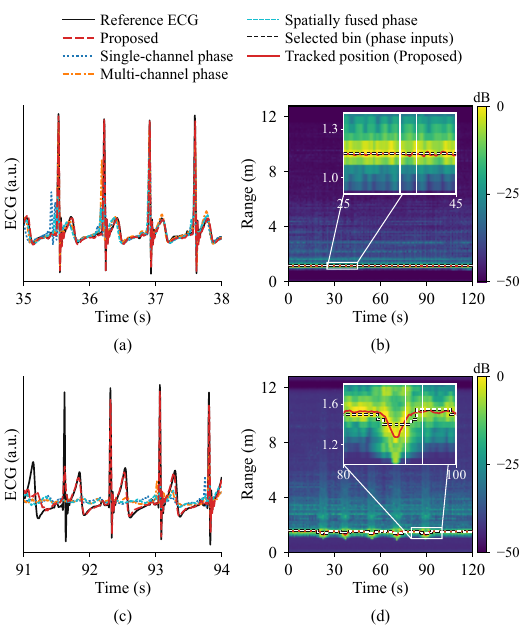}
\caption{ECG reconstruction and range-bin selection with different front ends. (a), (b) Still recording. (c), (d) Lean recording. The background of (b) and (d) is the dynamic power of the range profile, and the insets enlarge the boxed regions.}
\label{fig:frontend}
\end{figure}

Table~\ref{tab:replacement} lists the results of replacing each component. When the front end is replaced with three signal-processing inputs, the multi-channel and spatially fused phases perform similarly and better than the single-channel phase, indicating that combining channels recovers part of the cardiac information. However, the motion-second accuracy of the three inputs is at most 38.6\%, compared with 74.8\% for the proposed front end, a difference related to how the range bin is selected (Fig.~\ref{fig:frontend}). In the still recording, the range bin selected by the signal-processing front ends nearly coincides with the position tracked by the proposed front end, and all front ends reconstruct the heartbeats. In the lean recording, the chest moves across several range bins within a window, whereas the signal-processing front ends keep one range bin for the whole window. After the chest leaves this bin, its phase no longer reflects the cardiac vibration, and few R peaks are reconstructed. The proposed front end tracks the chest frame by frame and combines several sampling points, so its input remains on the chest during body motion.

When the waveform branch is replaced with three networks of similar size, the temporal convolutional network (TCN)~\cite{bai2018empirical} achieves the highest correlation, followed by the convolutional neural network (CNN)--Conformer~\cite{gulati2020conformer} of the cross-modal autoencoder (CMAE)~\cite{liu2024cross} and the CNN--bidirectional long short-term memory (BiLSTM) network~\cite{liu2026contactless}. ECG reconstruction requires both the context of the whole window, to distinguish the heartbeat from respiration and body motion, and sample-level temporal precision, to locate the R peaks. The CNN--BiLSTM and the CNN--Conformer model long-range dependencies on a downsampled sequence, which may lose fine temporal information, whereas the TCN keeps the full temporal resolution but lacks a multi-scale representation. The U-Net aggregates context through progressive downsampling and passes the fine features of each scale to the decoder through skip connections, which addresses both requirements. Its correlation is significantly higher than those of the three networks and higher in each of the five folds, with a larger margin on the lean recordings.

When the beat branch is replaced with four R-peak detectors that locate the beats from the morphology of the reconstructed waveform, two types of error appear. Pan--Tompkins~\cite{pan1985real} and Hamilton~\cite{hamilton2002open} rely on thresholds designed for measured ECG and mainly miss the lower and wider R peaks of the reconstructed ECG, whereas Elgendi~\cite{elgendi2010frequency} and NeuroKit2~\cite{makowski2021neurokit2} miss fewer beats but detect more QRS-like fluctuations as beats. The beat branch is trained directly on the beat targets and does not depend on the waveform morphology, so it misses fewer beats than all four detectors and produces fewer extra detections than Elgendi and NeuroKit2. Its per-second accuracy is significantly higher than those of the four detectors, and the advantage is largest in the motion seconds, where the detectors reach 29.5--53.1\%.

These results support the design of all three components. The front end retains the cardiac information of the moving chest, the U-shaped waveform branch combines context with temporal precision, and the beat branch makes heartbeat detection independent of the waveform morphology.

\begin{table}[!t]
\centering
\caption{Results of Component Replacement}
\label{tab:replacement}
\renewcommand{\arraystretch}{1.2}
\setlength{\tabcolsep}{2pt}
\begin{tabular*}{\columnwidth}{@{\extracolsep{\fill}}llcccc@{}}
\toprule
\multirow{2}{*}{Component} & \multirow{2}{*}{Replaced by} & \multicolumn{2}{c}{PCC} & \multicolumn{2}{c}{Acc (\%)}\\
\cmidrule(lr){3-4}\cmidrule(l){5-6}
 & & Still & Lean & Calm & Motion\\
\midrule
\multirow{3}{*}{Front end} & Single-channel phase & 0.673 & 0.487 & 93.6 & 34.5\\
 & Multi-channel phase & 0.769 & 0.593 & 95.9 & 38.6\\
 & Spatially fused phase & 0.781 & 0.602 & 96.3 & 35.3\\
\midrule
\multirow{3}{*}{\shortstack[l]{Waveform\\branch}} & CNN--BiLSTM~\cite{liu2026contactless} & 0.851 & 0.696 & -- & --\\
 & TCN~\cite{bai2018empirical} & 0.874 & 0.757 & -- & --\\
 & CNN--Conformer~\cite{liu2024cross} & 0.853 & 0.724 & -- & --\\
\midrule
\multirow{4}{*}{\shortstack[l]{Beat\\branch}} & Pan--Tompkins~\cite{pan1985real} & -- & -- & 98.7 & 31.3\\
 & Hamilton~\cite{hamilton2002open} & -- & -- & 98.0 & 29.5\\
 & Elgendi~\cite{elgendi2010frequency} & -- & -- & 99.5 & 53.1\\
 & NeuroKit2~\cite{makowski2021neurokit2} & -- & -- & 99.6 & 50.1\\
\midrule
\multicolumn{2}{l}{Proposed} & \textbf{0.940} & \textbf{0.858} & \textbf{99.8} & \textbf{74.8}\\
\bottomrule
\end{tabular*}
\end{table}

\subsection{Per-Second Reliability Evaluation}
\label{sec:rel_results}

\subsubsection{Error Identification and Calibration}
\label{sec:rel_calib}

\begin{figure}[!t]
\centering
\includegraphics[width=\columnwidth]{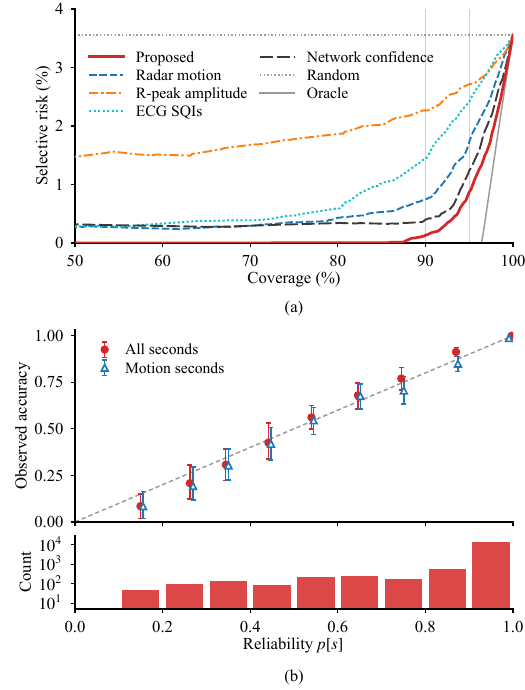}
\caption{Risk--coverage curves and calibration of the per-second reliability. (a) Risk--coverage curves over all seconds. (b) Calibration of the proposed $p[s]$ and its distribution.}
\label{fig:risk_calib}
\end{figure}

To evaluate whether $p[s]$ can select the reliable seconds for display, we computed its risk--coverage curve and calibration, as shown in Fig.~\ref{fig:risk_calib}. On the risk--coverage curve (Fig.~\ref{fig:risk_calib}(a)), accepting only the 90\% of seconds with the highest $p[s]$ gives an error rate of 0.13\%, and the remaining 10\% of seconds contain about 97\% of the wrong seconds. All 28 wrong calm seconds lie within the 5\% of calm seconds with the lowest $p[s]$. Among the motion seconds, the 39.5\% with $p[s]\geq0.9$ reach an accuracy of 98.7\%, whereas the other motion seconds reach only 59.2\%. Displaying only the seconds with high $p[s]$ therefore removes most errors, including those in the motion seconds.

On the calibration diagram (Fig.~\ref{fig:risk_calib}(b)), the observed accuracy of every bin is close to $p[s]$, with an ECE of 0.006 over all seconds and 0.016 over the motion seconds. The mean $p[s]$ differs from the observed accuracy by at most 0.012 for every subject and by only 0.003 in the quarter of seconds with the largest radar motion. The calibration model of $p[s]$ is fitted on the validation recordings, so these results show that its calibration generalizes to unseen recordings without noticeable overestimation for any subject or motion level. Therefore, $p[s]$ can serve both as a threshold for displaying only the reliable seconds and directly as the probability that each displayed second is correct.

\subsubsection{Comparison With Common Reliability Indicators}
\label{sec:rel_compare}

Table~\ref{tab:rel_evidence} compares $p[s]$ with four reliability indicators commonly used in the field and with Monte Carlo dropout, a sampling-based uncertainty estimate. For a fair comparison, all indicators were computed from the same beat detections and calibrated by the same method. The proposed $p[s]$ achieves a significantly higher AUROC than the four common indicators in all, calm, and motion seconds, and its selective risk is lower than theirs at every coverage shown in Fig.~\ref{fig:risk_calib}(a).

This difference is related to the types of error that each indicator reflects. The radar motion indicates whether the subject is moving, so it separates the motion seconds from the calm seconds but provides little information on the errors within the calm seconds, where its AUROC is 0.650. The R-peak amplitude shows the opposite pattern. It detects weakened outputs in the calm seconds, but its AUROC falls to 0.559 in the motion seconds. The ECG signal quality indices (SQIs) were designed to detect noise in measured ECG, whereas many reconstruction errors resemble normal beats. Of the 28 wrong calm seconds, 23 are judged reliable by the SQIs ($\geq0.8$), while $p[s]$ lowers 19 of them below 0.8. The network confidence is the detection confidence $I_1$ used alone, so it reflects spurious beats but not missed or misplaced beats. The three evidence terms of $p[s]$ correspond to the three types of error that make a second fail the per-second label. The detection confidence indicates spurious beats, the missed-beat evidence indicates missed beats, and the interval deviation indicates misplaced beats through the irregular intervals they cause.

Monte Carlo dropout achieves an AUROC similar to that of $p[s]$, and none of the differences is significant. However, it requires 20 forward passes for each window, whereas $p[s]$ is obtained from a single pass. Evidence matched to the per-second label therefore reaches the discrimination of sampling-based uncertainty estimation at a much lower computational cost.

\begin{table}[!t]
\centering
\caption{AUROC of Different Reliability Indicators}
\label{tab:rel_evidence}
\renewcommand{\arraystretch}{1.2}
\begin{tabular*}{\columnwidth}{@{\extracolsep{\fill}}lccc@{}}
\toprule
\multirow{2}{*}{Reliability indicator} & \multicolumn{3}{c}{AUROC}\\
\cmidrule(l){2-4}
 & All & Calm & Motion\\
\midrule
Radar motion~\cite{zhang2024monitoring} & 0.930 & 0.650 & 0.707\\
R-peak amplitude~\cite{lu2026contactless} & 0.747 & 0.958 & 0.559\\
ECG signal quality indices~\cite{li2008robust,clifford2012signal} & 0.894 & 0.830 & 0.644\\
Network confidence~\cite{hendrycks2016baseline} & 0.942 & 0.887 & 0.802\\
Monte Carlo dropout~\cite{gal2016dropout} & \textbf{0.986} & \textbf{0.997} & 0.879\\
\midrule
Proposed & 0.985 & 0.993 & \textbf{0.881}\\
\bottomrule
\end{tabular*}
\end{table}

\subsubsection{Evidence Ablation}
\label{sec:rel_ablation}

To examine the contribution of each evidence term, we removed $I_1$, $I_2$, and $I_3$ one at a time and refitted the logistic regression and the calibrator. Table~\ref{tab:rel_ablation} shows that removing any term significantly reduces the AUROC over all seconds, while the importance of each term differs between the calm and motion seconds.

In the calm seconds, removing $I_1$ causes the largest reduction, followed by $I_3$, whereas removing $I_2$ has no significant effect. Of the 28 wrong calm seconds, 19 contain a spurious or misplaced detection, which $I_1$ evaluates directly. A missed beat in a calm second also lengthens the beat interval and raises $I_3$, so the information provided by $I_2$ is largely covered by $I_3$ in these seconds.

In the motion seconds, removing $I_3$ or $I_2$ causes larger reductions, whereas removing $I_1$ has no significant effect. Most wrong motion seconds (331 of 530) contain both missed and spurious beats. These errors disrupt the beat intervals and leave high beat probabilities away from the detections, which are reflected by $I_3$ and $I_2$, respectively. The spurious detections also shorten the intervals, so $I_3$ largely covers the information provided by $I_1$ in these seconds. The three terms therefore complement each other. The term $I_1$ is most informative when the errors involve individual beats in a regular rhythm, whereas $I_2$ and $I_3$ are most informative when body motion disrupts several beats.

\begin{table}[!t]
\centering
\caption{Evidence Ablation}
\label{tab:rel_ablation}
\renewcommand{\arraystretch}{1.2}
\begin{tabular*}{\columnwidth}{@{\extracolsep{\fill}}cccccc@{}}
\toprule
\multicolumn{3}{c}{Evidence} & \multicolumn{3}{c}{AUROC}\\
\cmidrule(lr){1-3}\cmidrule(l){4-6}
$I_1$ & $I_2$ & $I_3$ & All & Calm & Motion\\
\midrule
 & \checkmark & \checkmark & 0.973 & 0.981 & 0.874\\
\checkmark & & \checkmark & 0.980 & 0.989 & 0.853\\
\checkmark & \checkmark & & 0.978 & 0.984 & 0.841\\
\midrule
\checkmark & \checkmark & \checkmark & \textbf{0.985} & \textbf{0.993} & \textbf{0.881}\\
\bottomrule
\end{tabular*}
\end{table}

\subsection{Deployment Analysis}
\label{sec:deployment}

This subsection analyzes the proposed system from the perspective of practical deployment. In practice, the personal data of a new user must first be recorded for training, and during operation the system must output a continuous ECG together with its per-second reliability in real time. Accordingly, we first analyze the amount of personal data required by a new user, and then analyze the window merging, display delay, and computational cost of the continuous output.

\subsubsection{Personal Data Requirement}
\label{sec:enrollment}

\begin{figure}[!t]
\centering
\includegraphics[width=\columnwidth]{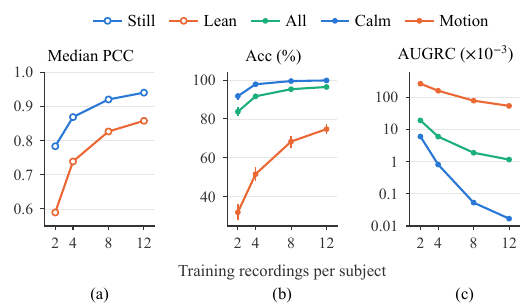}
\caption{Effect of the number of training recordings per subject. (a) Median PCC. (b) Per-second accuracy with 95\% confidence intervals. (c) AUGRC of $p[s]$.}
\label{fig:enrollment}
\end{figure}

To examine how much personal data a new user needs to record, we reduced the training recordings of each subject from 12 to 8, 4, and 2, with equal numbers of still and lean recordings, while keeping the validation and test recordings unchanged. The calm seconds require much less personal data than the motion seconds (Fig.~\ref{fig:enrollment}). With eight training recordings, the calm-second accuracy reaches 99.5\%, close to the 99.8\% of full training, and the calm-second AUGRC shows no significant difference. The correlation and the motion-second accuracy increase steadily with the number of recordings and still rise between 8 and 12 recordings. This difference is related to the variability of the two conditions. The radar signals of a subject sitting still are similar across recordings, so a few recordings cover them well, whereas the forward leans differ between recordings and require more examples to learn. Therefore, about 24~min of recording per subject (eight training and four validation recordings) is sufficient for reliable monitoring in the calm seconds, and additional recordings further improve the performance in the motion seconds, so the recording time can be chosen according to the application.

\subsubsection{Real-Time Continuous Output}
\label{sec:latency}

To determine how the window outputs are merged, we compared no merging, uniform averaging, and Hann weighting at a delay of 4~s (Table~\ref{tab:merge}). In no merging, each second is taken from the window in whose middle it lies. Hann weighting achieves a per-second accuracy comparable to that of uniform averaging and slightly higher than that of no merging. It also gives the most continuous output, with the sample-to-sample change at the whole-second boundaries as small as that within the seconds (seam ratio 1.00). Each window enters the Hann merging with a reduced weight and leaves it with a weight that falls to zero, whereas the other two methods replace or add a window with full weight at every boundary, which produces jumps. Hann weighting is therefore used in the proposed system.

Reducing the delay from 4 to 1~s lowers the per-second accuracy, most markedly in the motion seconds, and delays of 1 and 2~s cause significant reductions in all, calm, and motion seconds (Table~\ref{tab:delay}). A shorter delay leaves the latest second without its subsequent context, whereas at 4~s only one window is still missing, and it would give that second a small Hann weight. A delay of 4~s is therefore adopted as a trade-off between accuracy and real-time operation.

The computation for each second takes about 16--18~ms on an RTX 4060 Laptop GPU and about 54~ms on a single CPU thread, far below the 1-s update interval, which enables real-time operation. The resulting display delay of about 4.2~s consists of the 4-s merging delay and about 0.2~s for confirming each detected beat.

\begin{table}[!t]
\centering
\caption{Comparison of Merging Methods at a Delay of 4~s}
\label{tab:merge}
\renewcommand{\arraystretch}{1.2}
\begin{tabular*}{\columnwidth}{@{\extracolsep{\fill}}lccccc@{}}
\toprule
\multirow{2}{*}{Merging} & \multirow{2}{*}{Seam ratio} & \multirow{2}{*}{PCC} & \multicolumn{3}{c}{Acc (\%)}\\
\cmidrule(l){4-6}
 & & & All & Calm & Motion\\
\midrule
No merging & 1.44 & 0.909 & 96.26 & 99.77 & 73.56\\
Uniform & 1.69 & \textbf{0.911} & \textbf{96.56} & 99.74 & \textbf{76.03}\\
\midrule
Hann (proposed) & \textbf{1.00} & \textbf{0.911} & 96.44 & \textbf{99.79} & 74.80\\
\bottomrule
\end{tabular*}
\end{table}

\begin{table}[!t]
\centering
\caption{Comparison of Delays With Hann Merging}
\label{tab:delay}
\renewcommand{\arraystretch}{1.2}
\begin{tabular*}{\columnwidth}{@{\extracolsep{\fill}}cccccc@{}}
\toprule
\multirow{2}{*}{Delay (s)} & \multicolumn{3}{c}{Acc (\%)} & \multirow{2}{*}{Se (\%)} & \multirow{2}{*}{+P (\%)}\\
\cmidrule(lr){2-4}
 & All & Calm & Motion & & \\
\midrule
1 & 94.46 & 98.99 & 65.19 & 96.94 & 95.00\\
2 & 96.03 & 99.68 & 72.52 & \textbf{97.61} & 96.62\\
3 & 96.27 & 99.76 & 73.75 & 97.49 & 97.15\\
\midrule
4 (proposed) & \textbf{96.44} & \textbf{99.79} & \textbf{74.80} & 97.42 & \textbf{97.54}\\
\bottomrule
\end{tabular*}
\end{table}

\section{Discussion}
\label{sec:discussion}

This article presents a method that reconstructs the ECG end to end from raw radar signals and estimates its reliability second by second. The scope of the present study is discussed below to motivate future improvements toward practical monitoring.

First, the data were collected from healthy subjects in sinus rhythm, so the present study is scoped for sinus rhythm. Arrhythmias such as premature beats alter both the ECG waveform and the rhythm, and extending the system to them requires patient data, which remain scarce in radar-based ECG reconstruction~\cite{zhang2025radarode}. Future work will include subjects with arrhythmias to further examine the applicability of the system.

Second, the per-second reliability is derived from the outputs of the network, which keeps the computational cost low. Consequently, when the beat branch makes an error with high confidence, such as misplaced beats at regular intervals, the reliability of the affected second remains relatively high (Fig.~\ref{fig:examples}(a)). A possible solution is to incorporate evidence independent of the network, such as a separately trained second model or physical quantities that bypass the network.

Finally, the output is displayed with a delay of about 4~s, during which the subsequent windows covering each second are merged to improve the per-second accuracy. Owing to this delay, the system is not suited to settings that require an immediate ECG, such as defibrillation and pacing.
\section{Conclusion}
\label{sec:conclusion}
This article proposes a reliability-aware method for contactless ECG monitoring with an FMCW radar, which outputs a continuous ECG together with the reliability of each second. An end-to-end dual-branch network with a chest-tracking front end reconstructs the ECG waveform and detects the heartbeats directly from raw radar signals, and the detection confidence, missed-beat evidence, and interval deviation derived from its outputs are combined into a calibrated per-second reliability. Experimental results show that the reconstructed ECG correlates closely with the reference ECG on both the still and lean recordings, and that the per-second reliability effectively identifies the wrong seconds, which enables stable monitoring in recordings that include body motion. These results demonstrate the potential of the proposed method for continuous and contactless ECG monitoring.
\bibliographystyle{IEEEtran}
\bibliography{references}

@article{wang2026non,
  title={Non-Standard Single-Lead Wearable ECG Sensors for Atrial Fibrillation: Electrode Technologies, Lead Architectures, and Engineering Constraints-A Review},
  author={Wang, Yijing and Lyu, Qinghui and Rathnayake, Chamod and Chen, Wenjing and Thilakarathne, BL Sanjaya and Lai, Dakun},
  journal={IEEE Sensors Journal},
  year={2026},
  publisher={IEEE}
}

@article{meziane2025comparative,
  title={Comparative evaluation of flexible and rigid dry electrodes versus gel electrodes for reliable ECG monitoring in android wearable smart garment},
  author={Meziane, Nacera and Bouzid, Merouane and Meziane, Dalila and Kedir-Talha, Malika},
  journal={IEEE Sensors Journal},
  volume={25},
  number={6},
  pages={9747--9758},
  year={2025},
  publisher={IEEE}
}

@article{yuan2025state,
  title={State-of-the-art technologies and emerging trends in radar-based vital signs sensing: A review},
  author={Yuan, Tongyang and Kuo, Youyu and Ren, Aifeng and Huo, Runqi and Sun, Qing and Zahid, Adnan},
  journal={IEEE Sensors Journal},
  year={2025},
  publisher={IEEE}
}

@article{wang2024novel,
  title={A novel non-contact respiration and heartbeat detection method using frequency-modulated continuous wave radar},
  author={Wang, Yong and Liu, Heng and Xiang, Wei and Shui, Yuzhu and Guo, Lei and Zhou, Mu and Pang, Yu},
  journal={IEEE Sensors Journal},
  volume={24},
  number={7},
  pages={10434--10446},
  year={2024},
  publisher={IEEE}
}

@article{lu2024dual,
  title={Dual-modality electromechanical physiology source mapping},
  author={Lu, Guorui and Chen, Kangyu and Wang, Qi and Cai, Xiaohui},
  journal={IEEE Sensors Journal},
  volume={24},
  number={10},
  pages={16387--16396},
  year={2024},
  publisher={IEEE}
}

@article{jin2025reconstructing,
  title={Reconstructing ECG-like signals from millimeter-wave radar echoes: A generative adversarial network approach},
  author={Jin, Biao and Wu, Hao and Wang, Yi and Zhang, Zhenkai and Zhang, Xiangqun and Du, Genyuan},
  journal={IEEE Sensors Journal},
  volume={25},
  number={14},
  pages={27200--27208},
  year={2025},
  publisher={IEEE}
}

@article{wu2026skeletonhr,
  title={SkeletonHR: Robust Heart Rate Detection under movement conditions using a commodity mmWave radar sensor},
  author={Wu, Yingxiao and Zhou, Zhiyuan and Jiang, Zhongmin and Han, Jianping and Xu, Wenyao},
  journal={IEEE Sensors Journal},
  year={2026},
  publisher={IEEE}
}

@article{chen2025vehicle,
  title={Vehicle occupant detection and vital sign monitoring based on random body movement correction using millimeter-wave radar},
  author={Chen, Penghui and Du, Yang and Huang, Wenfeng and Bai, Yujing and Wei, Shaoming and Wang, Jun},
  journal={IEEE Sensors Journal},
  volume={25},
  number={12},
  pages={21945--21957},
  year={2025},
  publisher={IEEE}
}

@article{wu2023contactless,
  title={Contactless reconstruction of ECG and respiration signals with mmWave radar based on RSSRnet},
  author={Wu, Yingxiao and Ni, Haocheng and Mao, Changlin and Han, Jianping},
  journal={IEEE Sensors Journal},
  volume={24},
  number={5},
  pages={6358--6368},
  year={2023},
  publisher={IEEE}
}

@article{fusco2024deep,
  title={Deep learning classifier for robust artifact rejection in FMCW radar vital sensing},
  author={Fusco, Alessandra and Sakharov, Sviatoslav and Lavronenko, Kostiantyn and Hazra, Souvik and Servadei, Lorenzo and Wille, Robert},
  journal={IEEE Sensors Journal},
  volume={25},
  number={13},
  pages={23304--23311},
  year={2024},
  publisher={IEEE}
}

@article{rakshit2025multilevel,
  title={Multilevel Signal Quality Assessment and Noise Type Detection Framework for Quality-Aware Wearable ECG Monitoring Device},
  author={Rakshit, Manas and Maity, Soumen},
  journal={IEEE Sensors Journal},
  volume={25},
  number={16},
  pages={31110--31119},
  year={2025},
  publisher={IEEE}
}

@article{ukai2026multi,
  title={Multi-Channel Radar-Based Heartbeat Sensing with Deep Learning in a Monitoring Area},
  author={Ukai, Kazutoshi and Ishikawa, Tetsuya and Sakamoto, Takuya},
  journal={IEEE Sensors Journal},
  year={2026},
  publisher={IEEE}
}

@article{liu2023mmrh,
  title={MmRH: Noncontact vital sign detection with an FMCW mm-wave radar},
  author={Liu, Luyao and Zhang, Jie and Qu, Ying and Zhang, Sen and Xiao, Wendong},
  journal={IEEE Sensors Journal},
  volume={23},
  number={8},
  pages={8856--8866},
  year={2023},
  publisher={IEEE}
}

@article{siontis2021artificial,
  title={Artificial intelligence-enhanced electrocardiography in cardiovascular disease management},
  author={Siontis, Konstantinos C and Noseworthy, Peter A and Attia, Zachi I and Friedman, Paul A},
  journal={Nature Reviews Cardiology},
  volume={18},
  number={7},
  pages={465--478},
  year={2021},
  publisher={Nature Publishing Group UK, London}
}

@article{zhou2024skin,
  title={Skin-interfacing wearable biosensors for smart health monitoring of infants and neonates},
  author={Zhou, Lauren and Guess, Matthew and Kim, Ka Ram and Yeo, Woon-Hong},
  journal={Communications Materials},
  volume={5},
  number={1},
  pages={72},
  year={2024},
  publisher={Nature Publishing Group UK, London}
}

@article{paterniani2023radar,
  title={Radar-based monitoring of vital signs: A tutorial overview},
  author={Paterniani, Giacomo and Sgreccia, Daria and Davoli, Alessandro and Guerzoni, Giorgio and Di Viesti, Pasquale and Valenti, Anna Chiara and Vitolo, Marco and Vitetta, Giorgio M and Boriani, Giuseppe},
  journal={Proceedings of the IEEE},
  volume={111},
  number={3},
  pages={277--317},
  year={2023},
  publisher={IEEE}
}

@article{chen2022contactless,
  title={Contactless electrocardiogram monitoring with millimeter wave radar},
  author={Chen, Jinbo and Zhang, Dongheng and Wu, Zhi and Zhou, Fang and Sun, Qibin and Chen, Yan},
  journal={IEEE Transactions on Mobile Computing},
  volume={23},
  number={1},
  pages={270--285},
  year={2022},
  publisher={IEEE}
}

@inproceedings{cao2023research,
  title={Research on non-contact electrocardiogram monitoring based on millimeter-wave radar and residual Unet},
  author={Cao, Binyue and Zhao, Meiyun and Liu, Bingwen and Ping, Qinwen and He, Mi},
  booktitle={IET Conference Proceedings CP874},
  volume={2023},
  number={47},
  pages={248--255},
  year={2023},
  organization={IET}
}

@article{luo2024noncontact,
  author  = {Luo, Jingxue and Zhang, Yuanhui and Dai, Xiao and Fu, Duo and Liu, Kang},
  title   = {Non-contact {ECG} reconstruction algorithm based on millimeter wave radar},
  journal = {Telecommunications Science},
  volume  = {40},
  number  = {11},
  pages   = {50--65},
  year    = {2024},
  doi     = {10.11959/j.issn.1000-0801.2024238}
}

@article{zhang2024monitoring,
  title={Monitoring long-term cardiac activity with contactless radio frequency signals},
  author={Zhang, Bin-Bin and Zhang, Dongheng and Li, Yadong and Lu, Zhi and Chen, Jinbo and Wang, Haoyu and Zhou, Fang and Pu, Yu and Hu, Yang and Ma, Li-Kun and others},
  journal={Nature Communications},
  volume={15},
  number={1},
  pages={10598},
  year={2024},
  publisher={Nature Publishing Group UK, London}
}

@article{dong2019doppler,
  title={Doppler cardiogram: A remote detection of human heart activities},
  author={Dong, Shuqin and Zhang, Yi and Ma, Chao and Zhu, Chengkai and Gu, Zhitao and Lv, Qinyi and Zhang, Bin and Li, Changzhi and Ran, Lixin},
  journal={IEEE Transactions on Microwave Theory and Techniques},
  volume={68},
  number={3},
  pages={1132--1141},
  year={2019},
  publisher={IEEE}
}

@article{liu2024cross,
  title={A cross-modal autoencoder for contactless electrocardiography monitoring using frequency-modulated continuous wave radar},
  author={Liu, Kai-Chun and Peng, Sheng-Yu and Tsao, Yu and Liu, Che-Yu and Chen, Zhu-An and Han, Zong Han and Chen, Wen-Chi and Hsieh, Po-Quan and Li, You-Jin and Hsu, Yu-Juei and others},
  journal={IEEE Sensors Journal},
  volume={24},
  number={24},
  pages={41462--41473},
  year={2024},
  publisher={IEEE}
}

@article{kong2026toward,
  title={Toward Continuous and Contactless Cardiac Monitoring: A State-Space Approach With FMCW Radar},
  author={Kong, Xuelin and Zhou, Wenren and Wang, Bo and Guo, Yong-Xin},
  journal={IEEE Transactions on Instrumentation and Measurement},
  volume={75},
  pages={1--12},
  year={2026},
  publisher={IEEE}
}

@article{zhang2025high,
  title={From high-SNR radar signal to ECG: A transfer learning model with cardio-focusing algorithm for scenarios with limited data},
  author={Zhang, Yuanyuan and Zhao, Haocheng and Xiong, Sijie and Yang, Rui and Lim, Eng Gee and Yue, Yutao},
  journal={IEEE Transactions on Mobile Computing},
  year={2025},
  publisher={IEEE}
}

@article{zhang2025radarode,
  title={radarODE-MTL: a multitask learning framework with eccentric gradient alignment for robust radar-based ECG reconstruction},
  author={Zhang, Yuanyuan and Yang, Rui and Yue, Yutao and Lim, Eng Gee},
  journal={IEEE Transactions on Instrumentation and Measurement},
  volume={74},
  pages={1--15},
  year={2025},
  publisher={IEEE}
}

@article{li2025cuheart,
  title={CUHeart: ECG-grained unobtrusive mmWave cardiac monitoring for unconstrained scenarios},
  author={Li, Mupei and Ru, Yiwei and Wang, Yunlong and Liu, Yongji and Xu, Yanlin and Sun, Zhenan},
  journal={IEEE Transactions on Instrumentation and Measurement},
  year={2025},
  publisher={IEEE}
}

@article{gong2026multi,
  title={Multi-Scale Signal Quality Assessment for Reliable RF-Based Physiological Sensing},
  author={Gong, Hanqin and Li, Yadong and Liu, Fulong and Shi, Yuqian and Chen, Jinbo and Wang, Yi and Zhang, Dongheng and Hu, Yang and Chen, Yan},
  journal={Proceedings of the ACM on Interactive, Mobile, Wearable and Ubiquitous Technologies},
  volume={10},
  number={2},
  pages={1--32},
  year={2026},
  publisher={ACM, New York, NY, USA}
}

@article{lu2026contactless,
  title={Contactless 12-lead electrocardiogram via deep computational radar},
  author={Lu, Zhi and Chen, Jinbo and Zhang, Dongheng and Wang, Haoyu and Huang, Pengcheng and Zhou, Fang and Hu, Yang and Sun, Qibin and Gao, Min and Chen, Yan},
  journal={npj Biomedical Innovations},
  volume={3},
  number={1},
  pages={6},
  year={2026},
  publisher={Nature Publishing Group UK, London}
}

@article{zhao2026multi,
  title={Multi-Target Heart Rate Variability Detection Utilizing FMCW Radar Based on CNN-MHA-BiLSTM},
  author={Zhao, Yihang and Dong, Aiai and Xu, Hang and Zhang, Jianguo and Jin, Haiyuan and Liu, Li and Li, Jingxia and Li, Jianzhong},
  journal={IEEE Sensors Journal},
  year={2026},
  publisher={IEEE}
}

@article{xu2025wavegru,
  title={WaveGRU-Net: Robust non-contact ECG reconstruction via MIMO millimeter-wave radar and multi-scale semantic analysis},
  author={Xu, Dan and Xu, Yiming and Xu, Kaijie and Hu, Ze and Xing, Mengdao and Gini, Fulvio and Greco, Maria Sabrina},
  journal={Signal Processing},
  volume={237},
  pages={110108},
  year={2025},
  publisher={Elsevier}
}

@article{liu2026contactless,
  title={Contactless ECG Reconstruction from Millimeter-Wave Radar Signals Using a CNN-BiLSTM Network.},
  author={Liu, Mingda and Zhou, Xiaoyan and Ni, Bo and Yu, Qida and Zhao, Xinnan},
  journal={Electronics (2079-9292)},
  volume={15},
  number={16},
  pages={3732},
  year={2026}
}

@article{bai2018empirical,
  title={An empirical evaluation of generic convolutional and recurrent networks for sequence modeling},
  author={Bai, Shaojie and Kolter, J Zico and Koltun, Vladlen},
  journal={arXiv preprint arXiv:1803.01271},
  year={2018}
}

@article{gulati2020conformer,
  title={Conformer: Convolution-augmented transformer for speech recognition},
  author={Gulati, Anmol and Qin, James and Chiu, Chung-Cheng and Parmar, Niki and Zhang, Yu and Yu, Jiahui and Han, Wei and Wang, Shibo and Zhang, Zhengdong and Wu, Yonghui and others},
  journal={arXiv preprint arXiv:2005.08100},
  year={2020}
}

@article{pan1985real,
  title={A real-time QRS detection algorithm},
  author={Pan, Jiapu and Tompkins, Willis J},
  journal={IEEE transactions on biomedical engineering},
  number={3},
  pages={230--236},
  year={1985},
  publisher={IEEE}
}

@inproceedings{hamilton2002open,
  title={Open source ECG analysis},
  author={Hamilton, Pat},
  booktitle={Computers in cardiology},
  pages={101--104},
  year={2002},
  organization={IEEE}
}

@article{elgendi2010frequency,
  title={Frequency bands effects on QRS detection.},
  author={Elgendi, Mohamed and Jonkman, Mirjam and De Boer, Friso},
  journal={Biosignals},
  volume={2003},
  pages={2002},
  year={2010}
}

@article{makowski2021neurokit2,
  title={NeuroKit2: A Python toolbox for neurophysiological signal processing},
  author={Makowski, Dominique and Pham, Tam and Lau, Zen J and Brammer, Jan C and Lespinasse, Fran{\c{c}}ois and Pham, Hung and Sch{\"o}lzel, Christopher and Chen, SH Annabel},
  journal={Behavior research methods},
  volume={53},
  number={4},
  pages={1689--1696},
  year={2021},
  publisher={Springer}
}

@article{li2008robust,
  title={Robust heart rate estimation from multiple asynchronous noisy sources using signal quality indices and a Kalman filter},
  author={Li, Qiao and Mark, Roger G and Clifford, Gari D},
  journal={Physiological measurement},
  volume={29},
  number={1},
  pages={15--32},
  year={2008}
}

@article{clifford2012signal,
  title={Signal quality indices and data fusion for determining clinical acceptability of electrocardiograms},
  author={Clifford, Gari D and Behar, Joachim and Li, Qiao and Rezek, Iead},
  journal={Physiological measurement},
  volume={33},
  number={9},
  pages={1419--1433},
  year={2012},
  publisher={IOP Publishing}
}

@article{hendrycks2016baseline,
  title={A baseline for detecting misclassified and out-of-distribution examples in neural networks},
  author={Hendrycks, Dan and Gimpel, Kevin},
  journal={arXiv preprint arXiv:1610.02136},
  year={2016}
}

@inproceedings{gal2016dropout,
  title={Dropout as a bayesian approximation: Representing model uncertainty in deep learning},
  author={Gal, Yarin and Ghahramani, Zoubin},
  booktitle={international conference on machine learning},
  pages={1050--1059},
  year={2016},
  organization={PMLR}
}

@article{wang2021using,
  title={Using smart speakers to contactlessly monitor heart rhythms},
  author={Wang, Anran and Nguyen, Dan and Sridhar, Arun R and Gollakota, Shyamnath},
  journal={Communications biology},
  volume={4},
  number={1},
  pages={319},
  year={2021},
  publisher={Nature Publishing Group UK, London}
}

@inproceedings{bauder2025advantages,
  title={Advantages of MIMO Radar for Contactless Pulse Waveform Monitoring using End-to-End Learning},
  author={Bauder, Chandler J and Fathy, Aly E},
  booktitle={2025 IEEE Radio and Wireless Symposium (RWS)},
  pages={48--51},
  year={2025},
  organization={IEEE}
}

@article{taebi2019recent,
  title={Recent advances in seismocardiography},
  author={Taebi, Amirtah{\`a} and Solar, Brian E and Bomar, Andrew J and Sandler, Richard H and Mansy, Hansen A},
  journal={Vibration},
  volume={2},
  number={1},
  pages={64--86},
  year={2019},
  publisher={MDPI}
}

@article{gulizia2017anmco,
  title={ANMCO/AIIC/SIT Consensus Information Document: definition, precision, and suitability of electrocardiographic signals of electrocardiographs, ergometry, Holter electrocardiogram, telemetry, and bedside monitoring systems},
  author={Gulizia, Michele Massimo and Casolo, Giancarlo and Zuin, Guerrino and Morichelli, Loredana and Calcagnini, Giovanni and Ventimiglia, Vincenzo and Censi, Federica and Caldarola, Pasquale and Russo, Giancarmine and Leogrande, Lorenzo and others},
  journal={European Heart Journal Supplements},
  volume={19},
  number={suppl\_D},
  pages={D190--D211},
  year={2017},
  publisher={Oxford University Press}
}

@article{chowdhury2024ecg,
  title={ECG waveform generation from radar signals: A deep learning perspective},
  author={Chowdhury, Farhana Ahmed and Hosain, Md Kamal and Islam, Md Sakib Bin and Hossain, Md Shafayet and Basak, Promit and Mahmud, Sakib and Murugappan, M and Chowdhury, Muhammad EH},
  journal={Computers in Biology and Medicine},
  volume={176},
  pages={108555},
  year={2024},
  publisher={Elsevier}
}

@inproceedings{naeini2015obtaining,
  title={Obtaining well calibrated probabilities using bayesian binning},
  author={Naeini, Mahdi Pakdaman and Cooper, Gregory and Hauskrecht, Milos},
  booktitle={Proceedings of the AAAI conference on artificial intelligence},
  volume={29},
  number={1},
  year={2015}
}

@article{traub2024overcoming,
  title={Overcoming common flaws in the evaluation of selective classification systems},
  author={Traub, Jeremias and Bungert, Till J and L{\"u}th, Carsten T and Baumgartner, Michael and Maier-Hein, Klaus H and Maier-Hein, Lena and J{\"a}ger, Paul F},
  journal={Advances in neural information processing systems},
  volume={37},
  pages={2323--2347},
  year={2024}
}

@standard{aami_ec57,
  title        = {Testing and Reporting Performance Results of Cardiac Rhythm and {ST} Segment Measurement Algorithms},
  organization = {ANSI/AAMI},
  type         = {Standard},
  number       = {EC57:2012 (R2020)},
  year         = {2012}
}

@article{zhao2023cubelearn,
  title={Cubelearn: End-to-end learning for human motion recognition from raw mmwave radar signals},
  author={Zhao, Peijun and Lu, Chris Xiaoxuan and Wang, Bing and Trigoni, Niki and Markham, Andrew},
  journal={IEEE Internet of Things Journal},
  volume={10},
  number={12},
  pages={10236--10249},
  year={2023},
  publisher={IEEE}
}

@article{levine2016end,
  title={End-to-end training of deep visuomotor policies},
  author={Levine, Sergey and Finn, Chelsea and Darrell, Trevor and Abbeel, Pieter},
  journal={Journal of Machine Learning Research},
  volume={17},
  number={39},
  pages={1--40},
  year={2016}
}

@inproceedings{ronneberger2015u,
  title={U-net: Convolutional networks for biomedical image segmentation},
  author={Ronneberger, Olaf and Fischer, Philipp and Brox, Thomas},
  booktitle={International Conference on Medical image computing and computer-assisted intervention},
  pages={234--241},
  year={2015},
  organization={Springer}
}

@inproceedings{he2016deep,
  title={Deep residual learning for image recognition},
  author={He, Kaiming and Zhang, Xiangyu and Ren, Shaoqing and Sun, Jian},
  booktitle={Proceedings of the IEEE conference on computer vision and pattern recognition},
  pages={770--778},
  year={2016}
}

@article{sung2022lst,
  title={Lst: Ladder side-tuning for parameter and memory efficient transfer learning},
  author={Sung, Yi-Lin and Cho, Jaemin and Bansal, Mohit},
  journal={Advances in Neural Information Processing Systems},
  volume={35},
  pages={12991--13005},
  year={2022}
}

@article{shin2024separate,
  title={Separate and reconstruct: Asymmetric encoder-decoder for speech separation},
  author={Shin, Ui-Hyeop and Lee, Sangyoun and Kim, Taehan and Park, Hyung-Min},
  journal={Advances in Neural Information Processing Systems},
  volume={37},
  pages={52215--52240},
  year={2024}
}

@inproceedings{bachlechner2021rezero,
  title={Rezero is all you need: Fast convergence at large depth},
  author={Bachlechner, Thomas and Majumder, Bodhisattwa Prasad and Mao, Henry and Cottrell, Gary and McAuley, Julian},
  booktitle={Uncertainty in artificial intelligence},
  pages={1352--1361},
  year={2021},
  organization={PMLR}
}

@article{yu2019remote,
  title={Remote photoplethysmograph signal measurement from facial videos using spatio-temporal networks},
  author={Yu, Zitong and Li, Xiaobai and Zhao, Guoying},
  journal={arXiv preprint arXiv:1905.02419},
  year={2019}
}

@article{foscarin2024beat,
  title={Beat this! accurate beat tracking without dbn postprocessing},
  author={Foscarin, Francesco and Schl{\"u}ter, Jan and Widmer, Gerhard},
  journal={arXiv preprint arXiv:2407.21658},
  year={2024}
}

@article{crochiere1980weighted,
  title={A weighted overlap-add method of short-time Fourier analysis/synthesis},
  author={Crochiere, Ronald},
  journal={IEEE Transactions on Acoustics, Speech, and Signal Processing},
  volume={28},
  number={1},
  pages={99--102},
  year={1980},
  publisher={IEEE}
}

@article{vovk2015large,
  title={Large-scale probabilistic predictors with and without guarantees of validity},
  author={Vovk, Vladimir and Petej, Ivan and Fedorova, Valentina},
  journal={Advances in Neural Information Processing Systems},
  volume={28},
  year={2015}
}

@standard{iec60601_2_47,
  title        = {Medical Electrical Equipment---Part 2-47: Particular Requirements for the Basic Safety and Essential Performance of Ambulatory Electrocardiographic Systems},
  organization = {IEC},
  type         = {Standard},
  number       = {6{}0601-2-47:2012},
  year         = {2012}
}

@article{liao2026passive,
  title={Passive heart-rate monitoring during smartphone use in everyday life},
  author={Liao, Shun and Di Achille, Paolo and Wu, Jiang and Borac, Silviu and Wang, Jonathan and Liu, Xin and Teasley, Eric S and Cai, Lawrence and Yang, Yuzhe and Liu, Yun and others},
  journal={Nature},
  pages={1--9},
  year={2026},
  publisher={Nature Publishing Group UK, London}
}

\end{document}